\documentclass[a4paper,fleqn,review]{cas-sc}
\usepackage[numbers]{natbib}
\usepackage[T1]{fontenc}
\usepackage{lmodern}
\usepackage{amsmath,amssymb,amsfonts}
\usepackage{booktabs}
\usepackage{graphicx}
\usepackage{float}
\usepackage{caption}
\usepackage{url}
\usepackage{array}
\usepackage{multirow}
\newcommand{\doi}[1]{\href{https://doi.org/#1}{\nolinkurl{doi:#1}}}

\shorttitle{Photometric Rendering vs.\ Domain Shift in WCE Detection}
\shortauthors{Y. Wen and J. Zeng}

\begin{document}
\hfuzz=120pt
\let\WriteBookmarks\relax

\title[mode=title]{Disentangling Photometric Rendering from Domain Shift in Wireless Capsule Endoscopy Lesion Detection}

\author[1]{Yihao Wen}[orcid=0009-0004-7020-3871]
\cormark[1]
\ead{wenyihao239@gmail.com}
\affiliation[1]{organization={College of Computer Science and Technology (College of Data Science), Taiyuan University of Technology},
  addressline={No. 79 West Yingze Street},
  city={Taiyuan},
  postcode={030024},
  state={Shanxi},
  country={China}}

\author[2]{Jun Zeng}[orcid=0009-0001-4584-945X]
\ead{zeng.cqupt@gmail.com}
\affiliation[2]{organization={School of Software Engineering, Chongqing University of Posts and Telecommunications},
  addressline={No. 2 Chongwen Road, Nan'an District},
  city={Chongqing},
  postcode={400065},
  country={China}}

\cortext[1]{Corresponding author.}

\begin{abstract}
Color calibration and contrast enhancement are widely applied to wireless capsule endoscopy images to improve visual readability, yet their true impact on deep neural lesion detectors remains unclear because rendering changes are routinely confounded with train--test domain mismatch. We disentangle these factors through a controlled, multi-seed benchmark on the SEE-AI dataset across convolutional and Transformer detectors, systematically evaluating photometric renderings, local Laplacian enhancement, and augmentation strategies. Under matched training and testing, the tested photometric renderings have negligible impact on detection accuracy, remaining within random-seed variance; in contrast, cross-rendering mismatch triggers a 57--67\% collapse in average precision. Frozen foundation-model probes clarify this dissociation: endoscopy-pretrained EndoViT remains nearly invariant across renderings, varying by only 0.005 in area under the receiver operating characteristic curve, whereas general-domain DINOv2 stays discriminative but less stable, consistent with detector-level distribution shift rather than lost patch-level lesion cues. At inference, retraining-free CIELAB quantile alignment outperforms feature-level test-time adaptation baselines, preserving in-domain accuracy within tolerance and recovering up to 0.25 average precision on invertible shifts, while failing on local nonlinear contrast enhancement. At training time, dynamic per-epoch calibration-manifold augmentation outperforms standard hue--saturation--value jitter by over 0.10 in cross-rendering average precision at 0.97 retention and avoids its bleeding-detection degradation. Finally, constrained local detail enhancement faces a tight trade-off against lesion color deviation, and matched-sensitivity evaluation shows that fixed confidence thresholds invert cross-architecture false-positive rankings by 4--6$\times$.
\end{abstract}


\maketitle

\section{Introduction}
Wireless capsule endoscopy (WCE) captures 50,000--80,000 frames per small-bowel examination, where healthy mucosa dominates reading time and inflammatory or vascular lesions---such as erythema, erosions, angiodysplasia, and bleeding---differ from background tissue by subtle chromatic and textural cues~\cite{song2016,kim2018}. Because capsule optics, automatic exposure, and proprietary camera processing distort tissue appearance, color characterization and correction pipelines have been proposed to improve color reproduction~\cite{watine2023}. Subsequent detection studies on color-corrected datasets, however, observed mixed accuracy changes alongside altered box sizes and false-positive (FP) rates without isolating whether those effects stem from intrinsic image-information changes or from mismatch with a detector's training rendering~\cite{agossou2025}.

Concurrently, unconstrained contrast enhancement (e.g., contrast-limited adaptive histogram equalization, CLAHE, or generic sharpening) can amplify specular highlights, bile, and mucosal folds, potentially inflating normal-frame false alarms~\cite{zuiderveld1994}. In addition, conventional evaluation practices often rely on single random seeds, early stopping, or a single fixed confidence threshold, which can obscure small rendering effects or invert false-positive comparisons between heterogeneous detector architectures.

\textbf{Related work.}
Capsule endoscopy is a patient-friendly small-bowel examination, but frame-level reading remains labor-intensive~\cite{song2016,kim2018}. Public benchmarks such as SEE-AI~\cite{yokote2024} and Kvasir-Capsule~\cite{smedsrud2021} have enabled reproducible deep-learning studies, and systematic reviews report high pooled sensitivity for lesion detection~\cite{soffer2020,ohara2023}; early computer-assisted bleeding detection established color as a dominant cue for vascular lesions~\cite{figueiredo2013}. Color-reproduction pipelines aim at device-independent tissue appearance~\cite{watine2023}, and a recent controlled study examined how color correction changes pathology detection~\cite{agossou2025}. Relative to that single before/after comparison, we add an orthogonal photometric decomposition, explicit train--test rendering decoupling, a controlled TTA comparison, and dynamic manifold training. Enhancement methods range from stochastic color/contrast models~\cite{mohammed2018} and classical color transfer~\cite{reinhard2001} to CLAHE~\cite{zuiderveld1994} and local Laplacian filtering~\cite{paris2011,aubry2014}; perceptual differences are measured with CIEDE2000~\cite{luo2001,sharma2005}.

\textbf{Domain shift, adaptation, and detectors.}
Distribution shift is a central obstacle in medical imaging, and domain-generalization methods typically require retraining~\cite{zhou2022}. Test-time adaptation instead updates normalization statistics or inputs at inference~\cite{liang2024}; representative families include adaptive batch normalization~\cite{li2018}, test-time normalization~\cite{lim2023}, covariate-shift adaptation~\cite{schneider2020}, and adaptive quantile recalibration~\cite{mehrbod2026}. We use a CNN detector from the YOLO family~\cite{redmon2017,jocher2020} and a Transformer detector, RT-DETR~\cite{zhao2024}, and test whether image information survives rendering changes with frozen DINOv2~\cite{oquab2024} and EndoViT~\cite{batic2024} features.

\textbf{Evaluation.}
Lesion detection is a multiple-localization problem, for which free-response receiver operating characteristic (FROC) analysis is the appropriate operating-point tool~\cite{chakraborty1989}. We pair it with imaging-cluster bootstrap resampling~\cite{efron1993}, Holm correction across the condition family~\cite{holm1979}, and a joint superiority-and-non-inferiority intersection-union test (IUT)~\cite{berger1982} so that a condition must demonstrate both superior false-positive control and non-inferior sensitivity before being called safe.

To resolve these confounds, we construct a strictly controlled, common-source benchmark on SEE-AI~\cite{yokote2024} and make four contributions:
\begin{enumerate}
    \item \textbf{Controlled decoupling of rendering and domain shift:} Using imaging-cluster splits, multiple random seeds, and two heterogeneous architectures (CNN-based YOLOv5s and Transformer-based RT-DETR-L), we show that in-domain differences across six color/contrast renderings fall within seed noise, whereas cross-rendering mismatch causes 57--67\% AP\textsubscript{50} collapse. Frozen foundation-model probes locate the failure: endoscopy-pretrained EndoViT remains nearly invariant across renderings (spread 0.005), whereas general-domain DINOv2 is less stable but still discriminative, indicating a detector-level domain shift rather than a loss of patch-level lesion discriminability.
    \item \textbf{Complementary cross-rendering remedies and their boundaries:} Under a uniform protocol with a same-domain safety gate, we benchmark four retraining-free test-time adaptation methods and show that input-side 1D Lab quantile alignment preserves in-domain accuracy within tolerance, recovers most cross-rendering losses on invertible photometric shifts, and fails on high-frequency CLAHE. At training time, dynamic per-epoch calibration-manifold sampling (\textsf{Manifold-Dyn}) recovers most of the in-domain penalty of static augmentation while retaining 0.97 of cross-rendering accuracy, whereas standard \textsf{HSV-Aug} significantly degrades bleeding detection; static \textsf{Manifold-Aug} retains 1.00 relative to its own in-domain accuracy.
    \item \textbf{Empirical reference-deviation--detail boundary and mask audit:} A full-resolution parameter grid maps a tight trade-off between local detail enhancement and lesion reference color deviation, with only a small feasible region under strict perceptual and detail constraints. A bounding-box coverage audit combined with a mask-free ablation indicates that soft-mask degradation more plausibly arises from transition-band boundary artifacts than from widespread bounding-box occlusion.
    \item \textbf{Methodological benchmark standards:} We show that fixed confidence thresholds invert cross-architecture normal-frame false-positive rankings (at matched recall, RT-DETR-L yields 4--6$\times$ fewer false positives than YOLOv5s), establishing equal-sensitivity FROC analysis and dual-endpoint intersection-union testing as essential reporting practices.
\end{enumerate}

\section{Materials and Methods}
This study is reported with attention to reproducibility: cluster-isolated splits, fixed training budgets, multiple seeds, and release of code and evaluation metadata.

\subsection{Dataset and Leakage-Controlled Partition}
All experiments use the SEE-AI PillCam SB3 dataset~\cite{yokote2024}: 18,481 frames with 23,033 bounding-box annotations across 12 lesion classes (angiodysplasia, erosion, stenosis, lymphangiectasia, lymph-follicle, submucosal tumor, polyp-like lesion, bleeding, diverticulum, erythema/redness, foreign body, and vein) plus 6,161 normal frames. To reduce near-duplicate leakage, frames are grouped into 13,408 imaging clusters by a conservative perceptual rule (64-bit dHash Hamming distance $\le 8$ AND HSV-histogram cosine similarity $\ge 0.98$, restricted to filename-index gaps $\le 200$ to avoid transductive chaining); clusters, not frames, are then assigned wholesale to splits, so no cluster crosses splits. The index-gap restriction deliberately limits chaining and leaves 303 exact dHash matches between train and test, which we quantify below. The resulting splits contain train (12,936 images; 15,322 boxes; 4,661 normal), validation (2,773 images; 3,751 boxes; 777 normal), and test (2,772 images; 3,960 boxes; 723 normal; 2,011 clusters). All renderings are generated deterministically from identical source frames and stored as lossless PNGs. The public release contains no verified procedure/examination identifier, so this is an imaging-cluster split rather than a procedure-level split.

\subsection{Rendering Conditions, Soft-Masked FLLF, and Augmented Training}
Let $(L_o, a_o, b_o)$ denote the CIELAB coordinates of the uncorrected source frame \textsf{O} and $(L_c, a_c, b_c)$ those of the calibrated reference \textsf{S}. \textsf{S} is a surrogate fit computed solely from 920 public corrected training pairs (1,500 sampled pixels per image; $1.38\times10^6$ pixels) as a global $3\times3$ affine color-correction matrix plus offset in sRGB, $(R,G,B)_{\textsf{S}}=\operatorname{clip}((R,G,B)_{\textsf{O}}M^{\top}+b,\,0,\,255)$, where $M$ and $b$ are least-squares estimates on $4\times4$ block means of \textsf{O} and the public corrected images; validation median $\Delta E_{00}$ of \textsf{S} versus the public corrected reference is 0.96. This fit uses no test data and no nonlinear LCh/Lab regression; Lab/LCh coordinates are used for mixing and perceptual metrics below. We construct six pixel-aligned base renderings:
\begin{itemize}
    \item \textsf{O} ($\lambda=0, \eta=0$): original uncorrected frame;
    \item \textsf{S} ($\lambda=1, \eta=1$): calibrated baseline rendering;
    \item \textsf{L} ($\lambda=1, \eta=0$): calibrated lightness with original chroma;
    \item \textsf{X} ($\lambda=0, \eta=1$): original lightness with calibrated chroma;
    \item \textsf{H} ($\lambda=0.75, \eta=1.0$): joint linear lightness--chroma blend between \textsf{O} and \textsf{S} with no spatial detail filter;
    \item \textsf{E}: calibrated \textsf{S} followed by CLAHE on the $L^*$ channel ($\text{clipLimit}=1.0$)~\cite{zuiderveld1994}.
\end{itemize}

Equivalently, with the $(\lambda,\eta)$ values above, the base renderings use the CIELAB mixing rule $L_{\mathrm{mix}}=(1-\lambda)L_o+\lambda L_c$, $a_{\mathrm{mix}}=(1-\eta)a_o+\eta a_c$, and $b_{\mathrm{mix}}=(1-\eta)b_o+\eta b_c$, so \textsf{O} uses $(0,0)$, \textsf{S} $(1,1)$, \textsf{L} $(1,0)$, \textsf{X} $(0,1)$, and \textsf{H} $(0.75,1.0)$. 

To evaluate constrained spatial detail enhancement, we introduce the \textsf{D-mild} family combining specular-highlight/bile/field-of-view soft masking with masked release and a vectorized Fast Local Laplacian Filter (FLLF~\cite{paris2011,aubry2014}; $N=16$ reference levels, 5 pyramid scales, $\beta=1.0$ to suppress large-edge halos). Three variants are tested: mild soft-masked \textsf{D-mild} ($\Delta E_{00} \approx 1.0$), edge-of-budget \textsf{D-FLLF} ($\lambda=0.85, \eta=0.90, \alpha_{\text{llf}}=0.45, \sigma_r=0.12$; $V_{\mathrm{detail}} = 1.33\times$, lesion p95 $\Delta E_{00} = 4.89$), and \textsf{D-FLLF-nm} (identical FLLF parameters with the soft mask removed). For a $576\times576$ image $I$ with $L^*$ channel $L^*_I$, let $R$ be the union of annotated lesion bounding boxes eroded by 2 px and let $G_{\sigma=2}$ be a Gaussian filter of standard deviation 2 px. We define $\mathrm{HF\text{-}RMS}(I)=\sqrt{|R|^{-1}\sum_{p\in R}[L^*_I(p)-(G_{\sigma=2}*L^*_I)(p)]^2}$ and the formal detail ratio $V_{\mathrm{detail}}=\mathrm{HF\text{-}RMS}_{\mathrm{enh}}/\mathrm{HF\text{-}RMS}_{\mathrm{ref}}$, aggregated as the median over lesion-containing validation frames. $V_{\mathrm{detail}}$ measures high-frequency $L^*$ energy change inside the annotated box ROI rather than clinical subjective detail quality.

We further evaluate three training-time augmentation controls on YOLOv5s. Standard random color jitter (\textsf{HSV-Aug}) is the generic baseline. Physically constrained static \textsf{Manifold-Aug} samples $\lambda \sim \mathcal{U}(0,1)$, $\eta \sim \mathcal{U}(0.3,1)$, and a row-normalized $3\times 3$ color-correction-matrix (CCM) perturbation (diagonal $\sigma=0.04$, off-diagonal $\sigma=0.02$) once offline per training image. Dynamic \textsf{Manifold-Dyn} instead resamples the same physical parameters online inside the dataset loader at every epoch: for each training image, with probability $p=0.8$ it draws fresh $\lambda$, $\eta$, and CCM perturbation at load time and blends the source \textsf{O} and calibrated \textsf{S} frames accordingly, otherwise it uses \textsf{S}; validation and test sets remain fixed to \textsf{S}.

\noindent\begin{minipage}{\linewidth}
\centering
\includegraphics[width=\linewidth]{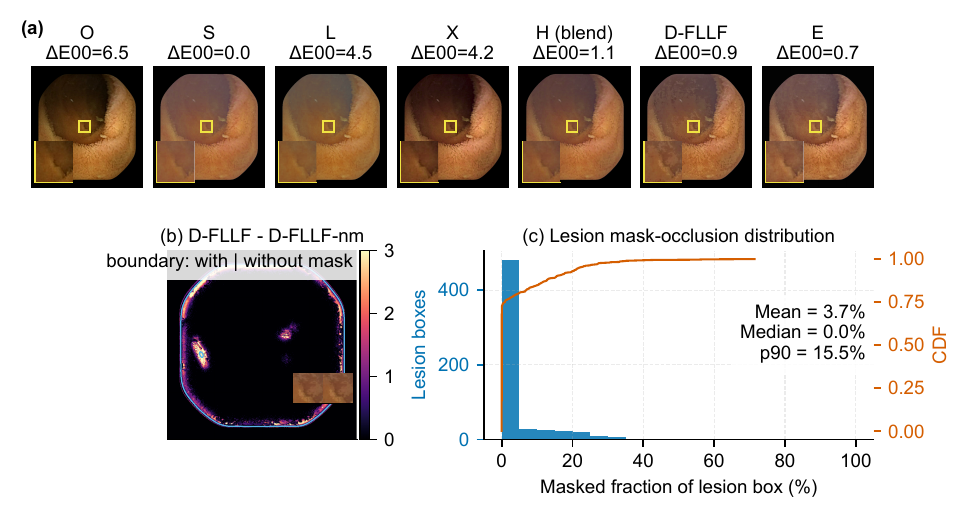}
\captionof{figure}{Shared rendering conditions and soft-mask lesion occlusion audit on SEE-AI. Each rendering is a deterministic experimental photometric transform applied to the same original source frame; no image content is synthesized.}
\label{fig:conditions}
\end{minipage}

\subsection{Detectors, Retraining-Free TTA, Probes, and Statistical Protocol}
We train two heterogeneous detector families across the available seeds (42, 1024, 2025, 3407; RT-DETR L/X/E use three seeds) with early stopping disabled (\texttt{patience=0}) and color/mosaic/mixup augmentations turned off for controlled photometric isolation:
\begin{itemize}
    \item \textbf{YOLOv5s}~\cite{jocher2020} (convolutional neural network, CNN; batch normalization, BatchNorm; non-maximum suppression, NMS): $576\times 576$, batch 64, 100 epochs, stochastic gradient descent (SGD) with cosine schedule, exponential moving average (EMA) final checkpoint.
    \item \textbf{RT-DETR-L}~\cite{zhao2024} (real-time detection transformer, RT-DETR; Transformer + LayerNorm; NMS-free): COCO-pretrained, $640\times 640$, batch 32, 50 epochs, AdamW ($\text{lr}=10^{-4}$) with automatic mixed precision (AMP).
\end{itemize}
All inference exports raw detections at $\text{conf}=0.001$ (NMS intersection-over-union (IoU) $=0.6$, $\text{max\_det}=300$, timeout truncation disabled) for uniform offline scoring. We report both $\text{conf}=0.24$ and validation-locked equal-sensitivity operating points.

For retraining-free cross-rendering repair, we compare four zero-gradient TTA methods under a same-domain safety criterion (negative AP\textsubscript{50} degradation $\le 0.005$ on calibrated \textsf{S}/\textsf{H} and $-0.006$ on \textsf{O}): test-time BatchNorm mixing (TTN~\cite{lim2023}), shallow-layer AdaBN~\cite{li2018}, global activation quantile recalibration (Global AQR~\cite{mehrbod2026}), and input-side one-dimensional CIE $L^*a^*b^*$ (Lab) quantile alignment (monotonically remapping target test quantiles to training-domain quantiles prior to inference). Target quantiles are estimated from a buffer of $N_{\text{target}}$ randomly sampled unlabeled target frames (per-channel 64-point quantiles); whether a contiguous opening-frame buffer from one examination matches this performance remains to be tested on external sequences with examination IDs because consecutive video frames are temporally correlated. To decouple representation quality from detector heads, we extract 300 lesion and 300 normal patches per rendering and evaluate frozen DINOv2~\cite{oquab2024} and EndoViT~\cite{batic2024} linear probes on the validation split.

Statistical comparisons resample at the imaging-cluster level ($B=2{,}000$ paired cluster-bootstrap replicates; percentile 95\% confidence intervals from the 2.5th and 97.5th percentiles) with Holm--Bonferroni correction across the 11-condition family~\cite{efron1993,holm1979}; confidence intervals are seed-42 cluster-bootstrap intervals, seed-level variability is reported separately as mean $\pm$ SD in Table~\ref{tab:indomain}, and Table~\ref{tab:stats} reports raw $p_{\text{IUT}}$ (all 11 contrasts yield Holm-adjusted $p_{\text{IUT}}=1.000$). The complete model $\times$ rendering $\times$ seed completion matrix is provided in the repository (\texttt{docs/seed\_completion\_matrix.md}). Following our pre-specified IUT~\cite{berger1982}, thresholds are locked on validation to match \textsf{S}'s sensitivity ($\text{recall}=0.498$ at $\text{conf}=0.24$), requiring both: (a) 95\% CI upper bound of normal-frame FP ratio ($\text{cond}/\textsf{S}$) $< 1.0$, and (b) 95\% CI lower bound of lesion-frame sensitivity difference ($\text{cond}-\textsf{S}$) $> -0.02$.

\section{Results}

\subsection{In-Domain Performance Across Dual Architectures}
Table~\ref{tab:indomain} summarizes matched-domain performance. Across the six standard renderings (\textsf{O}--\textsf{E}), four-seed YOLOv5s test AP\textsubscript{50} spans only 0.480--0.483 (range 0.0036, smaller than \textsf{S}'s seed SD of 0.0079), with 96--106 normal-frame FPs at $\text{conf}=0.24$. RT-DETR-L exhibits the same photometric invariance (0.605--0.618) at roughly $+0.13$ higher AP\textsubscript{50}. The static augmented-training controls lose in-domain AP\textsubscript{50} (\textsf{HSV-Aug}: 0.444; \textsf{Manifold-Aug}: 0.446), while \textsf{Manifold-Dyn} reaches 0.468. For spatial enhancement, mild \textsf{D-mild} is within seed noise of \textsf{S} (0.479 vs.\ 0.480) with higher FP (104 vs.\ 96), while strong FLLF (\textsf{D-FLLF}) drops to 0.468; removing the soft mask (\textsf{D-FLLF-nm}) improves both AP\textsubscript{50} (0.475) and FP (92 vs.\ 94).

\begin{table}[t]
\centering
\caption{In-domain test performance on SEE-AI (2,772 test frames; 723 normal frames). AP values are mean $\pm$ SD over available seeds. Fixed-threshold normal-frame FP is reported at $\text{conf}=0.24$.}
\label{tab:indomain}
\footnotesize
\setlength{\tabcolsep}{2pt}%
\begin{tabular}{lcccc}
\toprule
Condition & Architecture & Seeds & Test AP\textsubscript{50} (mean $\pm$ SD) & Normal FP (/723) \\
\midrule
\textsf{O} (original) & YOLOv5s & 4 & $0.480 \pm 0.004$ & 106 \\
\textsf{S} (calibrated) & YOLOv5s & 4 & $0.480 \pm 0.008$ & 96 \\
\textsf{L} (lightness only) & YOLOv5s & 4 & $0.482 \pm 0.005$ & 103 \\
\textsf{X} (chroma only) & YOLOv5s & 4 & $0.481 \pm 0.006$ & 102 \\
\textsf{H} (linear blend) & YOLOv5s & 4 & $\mathbf{0.483} \pm 0.005$ & 100 \\
\textsf{E} (\textsf{S} + CLAHE) & YOLOv5s & 4 & $0.482 \pm 0.002$ & 104 \\
\textsf{D-mild} (soft mask, mild) & YOLOv5s & 4 & $0.479 \pm 0.010$ & 104 \\
\textsf{D-FLLF} (FLLF + mask) & YOLOv5s & 4 & $0.468 \pm 0.005$ & 94 \\
\textsf{D-FLLF-nm} & YOLOv5s & 4 & $0.475 \pm 0.005$ & \textbf{92} \\
\textsf{HSV-Aug} & YOLOv5s & 4 & $0.444 \pm 0.013$ & 94 \\
\textsf{Manifold-Aug} & YOLOv5s & 4 & $0.446 \pm 0.010$ & 107 \\
\textsf{Manifold-Dyn} & YOLOv5s & 4 & $0.468 \pm 0.007$ & 99 \\
\midrule
\textsf{O} (original) & RT-DETR-L & 4 & $0.605 \pm 0.009$ & 294 \\
\textsf{S} (calibrated) & RT-DETR-L & 4 & $0.613 \pm 0.011$ & 337 \\
\textsf{L} (lightness only) & RT-DETR-L & 3 & $0.609 \pm 0.020$ & 298 \\
\textsf{X} (chroma only) & RT-DETR-L & 3 & $\mathbf{0.618} \pm 0.015$ & \textbf{292} \\
\textsf{H} (linear blend) & RT-DETR-L & 4 & $0.615 \pm 0.008$ & 298 \\
\textsf{E} (\textsf{S} + CLAHE) & RT-DETR-L & 3 & $0.613 \pm 0.008$ & 304 \\
\bottomrule
\end{tabular}
\end{table}

\textbf{Duplicate-frame sensitivity.}
The cluster rule is conservative rather than absolute: 303 test frames are exact dHash matches to a training frame, and 1,099 are within Hamming distance 2. Recomputing AP\textsubscript{50} after removing exact duplicates changed the seed-42 checkpoints from 0.4683 to 0.4702 (\textsf{S}), 0.4885 to 0.4898 (\textsf{H}), 0.4638 to 0.4657 (\textsf{D-FLLF}), and 0.6093 to 0.6082 (RT-DETR-L \textsf{S}); removing all $\le$2-bit matches gave 0.4639, 0.4799, 0.4539, and 0.5912, respectively. Equal-sensitivity normal-frame FP per image changed by at most 0.15, and no ranking or conclusion changed.

\subsection{Cross-Rendering Collapse, Frozen Probes, and Manifold Trade-Off}
When evaluated on mismatched renderings, both architectures suffer steep off-diagonal drops (Fig.~\ref{fig:decoupling} and Table~\ref{tab:cross}). On uncorrected \textsf{O}, \textsf{S}-trained models fall from 0.480 to 0.190 (YOLOv5s) and from 0.613 to 0.200 (4-seed RT-DETR-L). Lightness mismatch (\textsf{S}$|$\textsf{X}: 0.244 YOLO / 0.291 RT) is substantially more damaging than chroma mismatch (\textsf{S}$|$\textsf{L}: 0.369 / 0.489). Frozen foundation-model probes separate the two effects. Under cluster-isolated cross-validation, EndoViT remains nearly invariant across all six renderings (0.990--0.995; spread 0.005), whereas general-domain DINOv2 remains discriminative ($>0.82$ AUROC) but shows a 7.5\% spread (0.824--0.899). The earlier image-level split gave 0.975--0.981 for DINOv2, indicating that near-duplicate leakage inflated its absolute level; the clean probe uses cluster GroupKFold, in-pipeline scaling, and stratified sampling. Both probes contrast sharply with the 57--67\% detector collapse, so the collapse reflects detector-level domain shift rather than loss of patch-level linearly decodable lesion-vs-normal discriminability.

Table~\ref{tab:cross} reveals a sharp dichotomy between augmentation strategies. Clean \textsf{S} retains only 67\% of its accuracy off-diagonal (mean 0.322). Standard \textsf{HSV-Aug} loses in-domain accuracy without fixing domain shift (retention 0.78; \textsf{O} = 0.272). By contrast, \textsf{Manifold-Aug} raises off-diagonal AP\textsubscript{50} to 0.444 ($+0.122$ over \textsf{S}; retention 1.00), outperforming \textsf{S} on every unseen rendering (including \textsf{O}: $0.190 \to 0.432$) at a $-0.033$ in-domain trade-off. This retention is relative to its own lower in-domain AP\textsubscript{50} and comes with more normal-frame FPs (107 vs.\ 96), so it is a robustness--operating-point trade-off rather than a free gain.

Dynamic per-epoch sampling (\textsf{Manifold-Dyn}) recovers most of the in-domain penalty introduced by static \textsf{Manifold-Aug}: in-domain AP\textsubscript{50} is $0.468 \pm 0.007$ (vs.\ 0.446 for static) with 99 normal-frame FPs, while the off-diagonal mean rises to 0.453 (retention 0.97). It improves every rendering over static \textsf{Manifold-Aug} (\textsf{O}: 0.450 vs.\ 0.432; \textsf{E}: 0.429 vs.\ 0.419) and remains far above baseline \textsf{S} (off-diagonal 0.322, retention 0.67). Under the joint superiority-and-non-inferiority criterion it does not pass either endpoint (FP ratio 1.146 [0.895, 1.478]; $\Delta$Sens $-0.010$ [$-0.022, +0.004$]; $p=0.870$), and its $\Delta$AP\textsubscript{50} vs.\ \textsf{S} is $-0.003$ [$-0.021, +0.014$] (Holm 1.000); dynamic sampling thus recovers most of \textsf{S}'s in-domain accuracy while delivering the best absolute cross-rendering AP among augmentation controls.

\noindent\begin{minipage}{\linewidth}
\centering
\includegraphics[width=\linewidth]{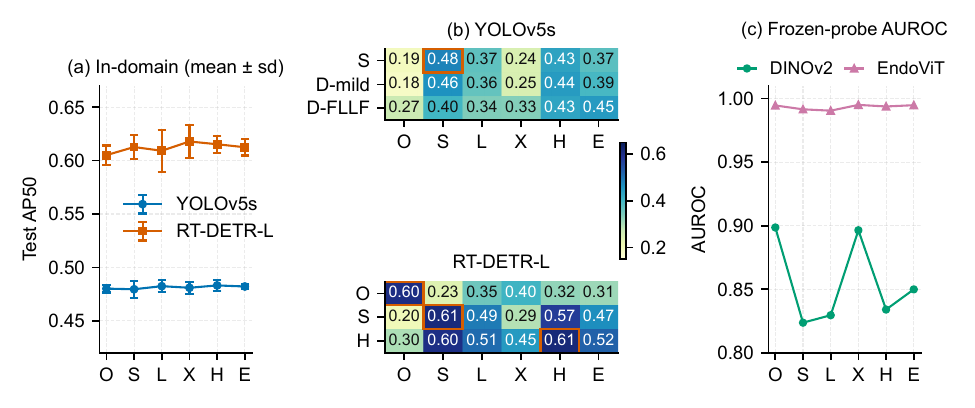}
\captionof{figure}{Decoupling image information from detector domain shift across architectures. Panel (c) reports cluster-isolated linear-probe AUROC.}
\label{fig:decoupling}
\end{minipage}

\begin{table}[t]
\centering
\caption{Cross-rendering test AP\textsubscript{50} with uniform multi-seed means. Off-diagonal mean averages all non-matched columns in \{\textsf{O}, \textsf{S}, \textsf{L}, \textsf{X}, \textsf{H}, \textsf{E}\}; Retention $=$ off-diagonal mean / own in-domain. For \textsf{D-mild} and \textsf{D-FLLF} the training rendering is not among the six columns, so all six cells are off-diagonal. \textsf{HSV-Aug}, \textsf{Manifold-Aug}, and \textsf{Manifold-Dyn} all use \textsf{S} as the matched column, which is excluded from their off-diagonal means.}
\label{tab:cross}
\footnotesize
\setlength{\tabcolsep}{2pt}%
\begin{tabular}{llccccccccc}
\toprule
Model & Train & \textsf{O} & \textsf{S} & \textsf{L} & \textsf{X} & \textsf{H} & \textsf{E} & Own & Off & Ret. \\
\midrule
YOLOv5s & \textsf{S} & 0.190 & \textbf{0.480} & 0.369 & 0.244 & 0.433 & 0.373 & 0.480 & 0.322 & 0.67 \\
YOLOv5s & \textsf{D-mild} & 0.180 & 0.459 & 0.363 & 0.246 & 0.443 & 0.393 & 0.479 & 0.347 & 0.73 \\
YOLOv5s & \textsf{D-FLLF} & 0.269 & 0.399 & 0.337 & 0.332 & 0.430 & 0.445 & 0.468 & 0.369 & 0.79 \\
YOLOv5s & \textsf{HSV-Aug} & 0.272 & 0.443 & 0.335 & 0.335 & 0.435 & 0.348 & 0.444 & 0.345 & 0.78 \\
YOLOv5s & \textsf{Manifold-Aug} & 0.432 & 0.446 & 0.447 & 0.458 & 0.465 & 0.419 & 0.446 & 0.444 & \textbf{1.00} \\
YOLOv5s & \textsf{Manifold-Dyn} & \textbf{0.450} & 0.468 & \textbf{0.456} & \textbf{0.459} & \textbf{0.469} & 0.429 & 0.468 & \textbf{0.453} & 0.97 \\
RT-DETR-L & \textsf{O} & \textbf{0.605} & 0.234 & 0.355 & 0.403 & 0.320 & 0.312 & 0.605 & 0.325 & 0.54 \\
RT-DETR-L & \textsf{S} & 0.200 & \textbf{0.613} & 0.489 & 0.291 & 0.575 & 0.465 & 0.613 & 0.404 & 0.66 \\
RT-DETR-L & \textsf{H} & 0.297 & 0.602 & 0.509 & 0.446 & \textbf{0.615} & 0.521 & 0.615 & 0.475 & 0.77 \\
\bottomrule
\end{tabular}
\end{table}

\subsection{Retraining-Free Test-Time Adaptation Comparison}
Table~\ref{tab:tta} compares four retraining-free TTA methods on YOLOv5s under the same protocol. TTN, shallow AdaBN, and Global AQR lose 0.020--0.060 AP\textsubscript{50} on matched domains (e.g., \textsf{S}$\to$\textsf{S}: 0.468 $\to$ 0.408/0.430/0.432). Input-side 1D Lab alignment is the only method within 0.006 of no-TTA (\textsf{O}$\to$\textsf{O}: $-0.006$; \textsf{S}$\to$\textsf{S}: $-0.004$; \textsf{H}$\to$\textsf{H}: $-0.002$) and gives the largest recovery on every invertible shift (\textsf{O}$\to$\textsf{S}: 0.317 vs.\ 0.184; \textsf{S}$\to$\textsf{O}: 0.349 vs.\ 0.182; \textsf{S}$\to$\textsf{X}: 0.363 vs.\ 0.252; \textsf{H}$\to$\textsf{O}: 0.421 vs.\ 0.287). On \textsf{S}$\to$\textsf{O}, a 30-frame buffer reaches $0.348\pm0.011$ versus 0.349 with all target frames (five draws). On high-frequency CLAHE (\textsf{H}$\to$\textsf{E}) all four methods degrade (0.420 $\to$ 0.388--0.410), defining the boundary of global photometric adaptation.

On 4-seed RT-DETR-L (Fig.~\ref{fig:remedies}), input-side Lab alignment yields even larger gains and compresses cross-domain seed variance by an order of magnitude: \textsf{S}$|$\textsf{O} rises from $0.200 \pm 0.073$ to $0.451 \pm 0.003$, \textsf{H}$|$\textsf{O} from $0.297 \pm 0.143$ to $0.546 \pm 0.013$, \textsf{S}$|$\textsf{X} from $0.291 \pm 0.031$ to $0.457 \pm 0.021$, and \textsf{S}$|$\textsf{E} from $0.465 \pm 0.024$ to $0.545 \pm 0.008$, while preserving same-domain stability (\textsf{O}$|$\textsf{O}: $+0.002$, \textsf{S}$|$\textsf{S}: $0.000$, \textsf{H}$|$\textsf{H}: $-0.003$) and reproducing the CLAHE boundary on \textsf{H}$|$\textsf{E} ($0.521 \to 0.479$).

\begin{table}[t]
\centering
\caption{Retraining-free TTA comparison on YOLOv5s (seed 42, strict test AP\textsubscript{50}). Top block: same-domain safety gate ($\le 0.005$ on \textsf{S}/\textsf{H}; $-0.006$ on \textsf{O}). Bottom block: cross-rendering pairs.}
\label{tab:tta}
\footnotesize
\setlength{\tabcolsep}{2pt}%
\begin{tabular}{lccccc}
\toprule
Train $\to$ Test & Zero-Adapt & TTN & Shallow AdaBN & Global AQR & Input Lab \\
\midrule
\textsf{O} $\to$ \textsf{O} & 0.478 & 0.428 & 0.437 & 0.445 & \textbf{0.472} \\
\textsf{S} $\to$ \textsf{S} & 0.468 & 0.408 & 0.430 & 0.432 & \textbf{0.464} \\
\textsf{H} $\to$ \textsf{H} & 0.488 & 0.435 & 0.467 & 0.459 & \textbf{0.486} \\
\midrule
\textsf{O} $\to$ \textsf{S} & 0.184 & 0.258 & 0.222 & 0.166 & \textbf{0.317} \\
\textsf{S} $\to$ \textsf{O} & 0.182 & 0.289 & 0.266 & 0.202 & \textbf{0.349} \\
\textsf{S} $\to$ \textsf{X} & 0.252 & 0.314 & 0.310 & 0.266 & \textbf{0.363} \\
\textsf{H} $\to$ \textsf{O} & 0.287 & 0.362 & 0.383 & 0.294 & \textbf{0.421} \\
\textsf{H} $\to$ \textsf{E} & \textbf{0.420} & 0.388 & 0.410 & 0.408 & 0.394 \\
\bottomrule
\end{tabular}
\end{table}

\noindent\begin{minipage}{\linewidth}
\centering
\includegraphics[width=\linewidth]{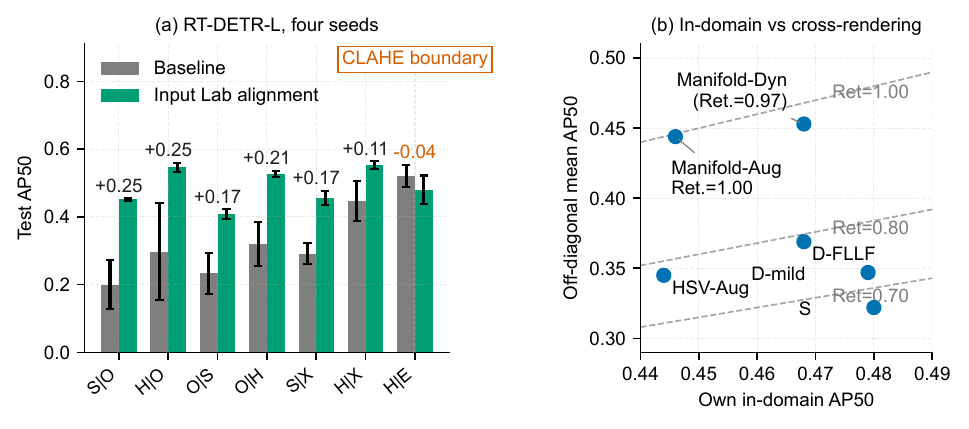}
\captionof{figure}{Complementary cross-rendering remedies: deployment-side Lab alignment and training-side calibration-manifold augmentation.}
\label{fig:remedies}
\end{minipage}

\begin{table}[t]
\centering
\caption{Color-space and channel ablation for input-side alignment (YOLOv5s, seed 42; $Q=64$, $N_{\text{ref}}=300$). Values are test AP\textsubscript{50}. The same-domain rows show the $\le 0.005$ safety gate; bold marks the best value per row.}
\label{tab:labablate}
\footnotesize
\setlength{\tabcolsep}{2pt}%
\begin{tabular}{lcccccc}
\toprule
Pair & No TTA & RGB & HSV & Lab (full) & Lab $L$ only & Lab $ab$ only \\
\midrule
\textsf{S}$\to$\textsf{S} & \textbf{0.468} & 0.463 & 0.463 & 0.464 & 0.465 & 0.467 \\
\textsf{H}$\to$\textsf{H} & \textbf{0.488} & 0.482 & 0.486 & 0.486 & 0.486 & 0.485 \\
\midrule
\textsf{S}$\to$\textsf{O} & 0.182 & 0.266 & 0.226 & \textbf{0.349} & 0.243 & 0.250 \\
\textsf{S}$\to$\textsf{X} & 0.252 & 0.260 & 0.233 & \textbf{0.363} & 0.363 & 0.249 \\
\textsf{H}$\to$\textsf{O} & 0.287 & 0.314 & 0.274 & \textbf{0.421} & 0.338 & 0.320 \\
\textsf{H}$\to$\textsf{E} & \textbf{0.420} & 0.403 & 0.404 & 0.394 & 0.395 & \textbf{0.420} \\
\bottomrule
\end{tabular}
\end{table}

Table~\ref{tab:labablate} isolates the mechanism behind input-side alignment. On invertible photometric shifts, full Lab alignment is strongest (\textsf{S}$\to$\textsf{O} $+0.167$; \textsf{S}$\to$\textsf{X} $+0.112$; \textsf{H}$\to$\textsf{O} $+0.134$), whereas RGB and HSV help much less and $ab$-only is consistently weak. $L$-only matches full Lab on \textsf{S}$\to$\textsf{X} but not on \textsf{S}$\to$\textsf{O}, showing that lightness alignment carries most of the gain when the shift is mostly lightness. On CLAHE (\textsf{H}$\to$\textsf{E}) Lab is slightly negative ($-0.025$), locating the high-frequency boundary. The result is not tuned: $Q=16$ gives 0.343 on \textsf{S}$\to$\textsf{O} versus 0.349 at $Q=64$, and $N_{\text{ref}}=500/2000$ stay within 0.004 of $N_{\text{ref}}=300$.

\textbf{Target-sample-size sensitivity.}
Using five random draws per buffer size, input-side Lab alignment saturated quickly. On \textsf{S}$\to$\textsf{O}, AP\textsubscript{50} was $0.348\pm0.011$ at 30 frames, $0.344\pm0.008$ at 100, $0.350\pm0.003$ at 300, $0.349\pm0.001$ at 1,000, and 0.349 with the full 2,772-frame test set (no-TTA 0.182). On \textsf{S}$\to$\textsf{X}, the corresponding values were $0.360\pm0.010$, $0.358\pm0.006$, $0.362\pm0.004$, $0.363\pm0.001$, and 0.363 (no-TTA 0.252); on \textsf{H}$\to$\textsf{O}, $0.423\pm0.011$, $0.416\pm0.009$, $0.423\pm0.002$, $0.419\pm0.002$, and 0.421 (no-TTA 0.287). A 30-frame buffer already captured most of the gain; increasing to 300+ frames reduced variance without a systematic improvement.

\subsection{Equal-Sensitivity Reversal, Statistical Testing, and Subgroups}
At $\text{conf}=0.24$, YOLOv5s operates at $\text{recall}=0.498$ whereas RT-DETR-L operates at $\text{recall}=0.781$. When both architectures are locked to $\text{recall}=0.781$ on validation (Fig.~\ref{fig:froc}), test normal-frame FPs invert dramatically: RT-DETR-L produces 319--445 FPs across the six renderings, whereas YOLOv5s rises to 1,768--2,211 FPs (4--6$\times$ higher, and 2,462 for \textsf{D-FLLF}).

\noindent\begin{minipage}{\linewidth}
\centering
\includegraphics[width=\linewidth]{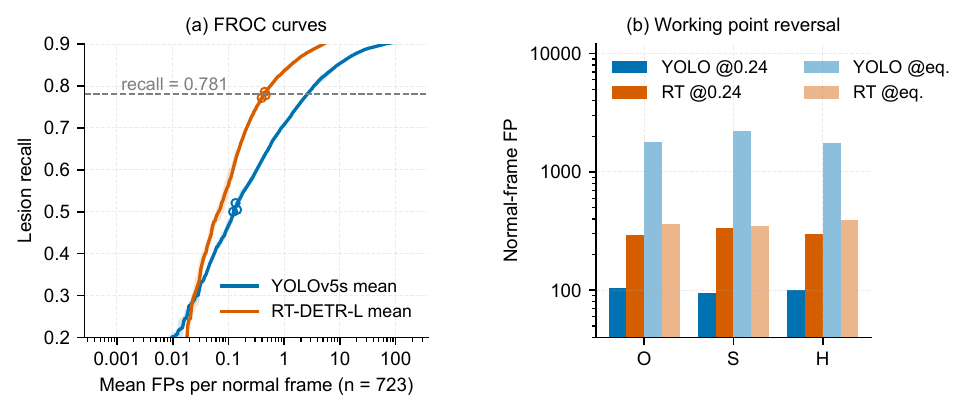}
\captionof{figure}{Equal-sensitivity FROC analysis demonstrating operating-point reversal between architectures. Curves are means across the O, S, and H renderings; shaded bands span the three renderings, and open circles mark the $\text{conf}=0.24$ operating points. (a) Mean FPs per normal frame; (b) total normal-frame FPs over 723 normal frames; both panels compare the two architectures under their respective training configurations.}
\label{fig:froc}
\end{minipage}

Table~\ref{tab:stats} reports imaging-cluster bootstrap statistical testing on YOLOv5s (seed 42). Under the pre-specified joint superiority-and-non-inferiority criterion, no rendering achieved a statistically significant normal-frame FP reduction with non-inferior lesion sensitivity over \textsf{S} (0/11 conditions). \textsf{Manifold-Aug} is the only condition with a statistically significant in-domain FP increase (ratio 1.483, 95\% CI [1.149, 1.983]). On $\Delta\text{AP}_{50}$ after Holm correction, only the two in-domain augmentation penalties survive (\textsf{HSV-Aug}: $-0.0366$, \textsf{Manifold-Aug}: $-0.0349$, Holm $p=0.022$); the dynamic variant is neutral ($-0.003$, Holm 1.000, IUT $p=0.870$). Across four selected mucosal and vascular lesion categories (erythema/redness, erosion, bleeding, angiodysplasia) (Table~\ref{tab:ibd}), only \textsf{HSV-Aug} on Bleeding survives Holm correction ($\Delta=-0.115$, Holm $p<0.001$), consistent with hue jitter degrading chromatic cues relevant to bleeding; the mechanism is not isolated by this experiment.

\begin{table}[t]
\centering
\caption{Imaging-cluster paired bootstrap tests vs.\ calibrated baseline \textsf{S} (YOLOv5s, seed 42). CIs are imaging-cluster bootstrap at seed 42; seed-level variability is reported in Table~\ref{tab:indomain}. Table~\ref{tab:stats} reports raw $p_{\text{IUT}}$ (all 11 contrasts yield Holm-adjusted $p_{\text{IUT}}=1.000$). Because \textsf{S} (seed 42) (0.468) is the lowest of \textsf{S}'s four seeds, seed-42 $\Delta$AP\textsubscript{50} point estimates shift slightly upward relative to Table~\ref{tab:indomain}, yet no positive contrast survives Holm correction.}
\label{tab:stats}
\footnotesize
\setlength{\tabcolsep}{2pt}%
\begin{tabular}{lccccc}
\toprule
Condition vs.\ \textsf{S} & $\Delta$AP\textsubscript{50} [95\% CI] & Holm & $\Delta$Sens [95\% CI] & FP Ratio [95\% CI] & $p_{\text{IUT}}$ \\
\midrule
\textsf{O} & $+0.0106$ [$-0.0043, +0.0273$] & 0.740 & $-0.012$ [$-0.024, -0.001$] & 1.057 [0.798, 1.393] & 0.688 \\
\textsf{L} & $+0.0154$ [$-0.0005, +0.0313$] & 0.384 & $-0.010$ [$-0.020, +0.001$] & 0.943 [0.704, 1.200] & 0.315 \\
\textsf{X} & $+0.0067$ [$-0.0080, +0.0218$] & 1.000 & $-0.010$ [$-0.021, +0.001$] & 0.851 [0.653, 1.069] & 0.092 \\
\textsf{H} & $+0.0196$ [$+0.0032, +0.0378$] & 0.144 & $-0.003$ [$-0.015, +0.010$] & 0.954 [0.762, 1.179] & 0.346 \\
\textsf{E} & $+0.0175$ [$+0.0023, +0.0334$] & 0.256 & $+0.001$ [$-0.011, +0.012$] & 1.046 [0.793, 1.338] & 0.649 \\
\textsf{D-mild} & $+0.0179$ [$+0.0002, +0.0350$] & 0.336 & $+0.003$ [$-0.010, +0.018$] & 1.000 [0.766, 1.246] & 0.522 \\
\textsf{D-FLLF} & $-0.0045$ [$-0.0192, +0.0111$] & 1.000 & $-0.014$ [$-0.028, -0.002$] & 1.138 [0.931, 1.441] & 0.915 \\
\textsf{D-FLLF-nm} & $+0.0108$ [$-0.0043, +0.0259$] & 0.740 & $+0.001$ [$-0.014, +0.014$] & 1.092 [0.881, 1.353] & 0.815 \\
\textsf{HSV-Aug} & $\mathbf{-0.0366}$ [$-0.0603, -0.0147$] & \textbf{0.022} & $-0.003$ [$-0.015, +0.011$] & 1.115 [0.903, 1.373] & 0.852 \\
\textsf{Manifold-Aug} & $\mathbf{-0.0349}$ [$-0.0569, -0.0121$] & \textbf{0.022} & $+0.003$ [$-0.010, +0.016$] & \textbf{1.483} [1.149, 1.983] & 0.999 \\
\textsf{Manifold-Dyn} & $-0.0032$ [$-0.0205, +0.0141$] & 1.000 & $-0.010$ [$-0.022, +0.004$] & 1.146 [0.895, 1.478] & 0.870 \\
\bottomrule
\end{tabular}
\end{table}

\begin{table}[t]
\centering
\caption{Per-class test AP\textsubscript{50} on four selected mucosal and vascular lesion categories. The bold value is the sole contrast surviving Holm correction ($\Delta=-0.115$, Holm $p<0.001$; 4/4 seeds show lower \textsf{HSV-Aug} Bleeding AP, per-seed $\Delta=0.092$--$0.133$).}
\label{tab:ibd}
\footnotesize
\setlength{\tabcolsep}{2pt}%
\begin{tabular}{lcccccccc}
\toprule
 & \multicolumn{4}{c}{YOLOv5s} & \multicolumn{4}{c}{RT-DETR-L (seed mean)} \\
Condition & Angio. & Erosion & Bleeding & Redness & Angio. & Erosion & Bleeding & Redness \\
\midrule
\textsf{S} & 0.405 & 0.666 & 0.542 & 0.226 & 0.490 & 0.746 & 0.662 & 0.478 \\
\textsf{O} & 0.420 & 0.658 & 0.548 & 0.246 & 0.481 & 0.743 & 0.637 & 0.514 \\
\textsf{H} & 0.423 & 0.670 & 0.552 & 0.245 & 0.504 & 0.758 & 0.648 & 0.509 \\
\textsf{E} & 0.411 & 0.654 & 0.532 & 0.231 & 0.470 & 0.743 & 0.646 & 0.494 \\
\textsf{D-FLLF} & 0.434 & 0.644 & 0.533 & 0.227 & --- & --- & --- & --- \\
\textsf{Manifold-Aug} & 0.401 & 0.631 & 0.494 & 0.229 & --- & --- & --- & --- \\
\textsf{HSV-Aug} & 0.394 & 0.649 & \textbf{0.427} & 0.190 & --- & --- & --- & --- \\
\bottomrule
\end{tabular}
\end{table}

\subsection{Empirical Feasibility Boundary and Mask Audit}
Across the 63-point full-resolution FLLF grid evaluated on 100 lesion-containing and 50 normal validation frames (150 frames total; all $\Delta E_{00}$ values are reference-relative to surrogate \textsf{S}) (Fig.~\ref{fig:feasible}), global median $\Delta E_{00}$ spanned 0.75--1.45, $V_{\mathrm{detail}}$ spanned 1.12--1.49, and lesion p95 $\Delta E_{00}$ spanned 2.85--9.71, yielding 6/63 points meeting $V_{\mathrm{detail}} \ge 1.25$, median $\Delta E_{00} \le 2.5$, and lesion p95 $\le 5.0$, and 3/63 meeting $V_{\mathrm{detail}} \ge 1.30$ (maximum 1.382 at $\lambda=0.90$, $\alpha=0.45$, $\sigma=0.14$; median $\Delta E_{00}=0.85$, p95 $=4.87$). All 63 points satisfy $\Delta E_{00} \le 2.5$, while 20 satisfy p95 $\le 5.0$. This is an exploratory empirical envelope, not a general impossibility result. In the 600-box mask audit (Fig.~\ref{fig:conditions}), masks covered only 3.7\% of the annotated lesion bounding-box area on average (median 0.0\%, p90 15.5\%); as pixel-level lesion segmentation masks were unavailable, this audit quantifies overlap with annotated bounding boxes rather than true lesion tissue area. These results argue against widespread bounding-box occlusion and make boundary/mask-transition artifacts the more plausible explanation; 15.2\% of boxes still exceed 10\% masking.

\noindent\begin{minipage}{\linewidth}
\centering
\includegraphics[width=0.58\linewidth]{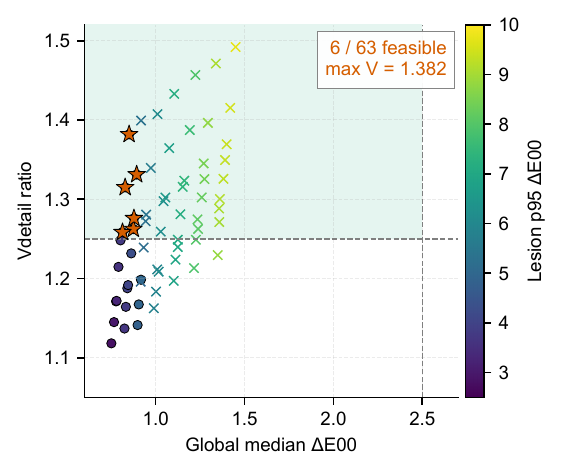}
\captionof{figure}{63-point FLLF feasible-region frontier on 100 lesion-containing and 50 normal validation frames: 6/63 feasible at $V_{\mathrm{detail}}\ge1.25$ (3/63 at $\ge1.30$) under median $\Delta E_{00}\le2.5$ and lesion p95 $\le5.0$; maximum $V_{\mathrm{detail}}=1.382$ under both color constraints.}
\label{fig:feasible}
\end{minipage}

\noindent\begin{minipage}{\linewidth}
\centering
\includegraphics[width=\linewidth]{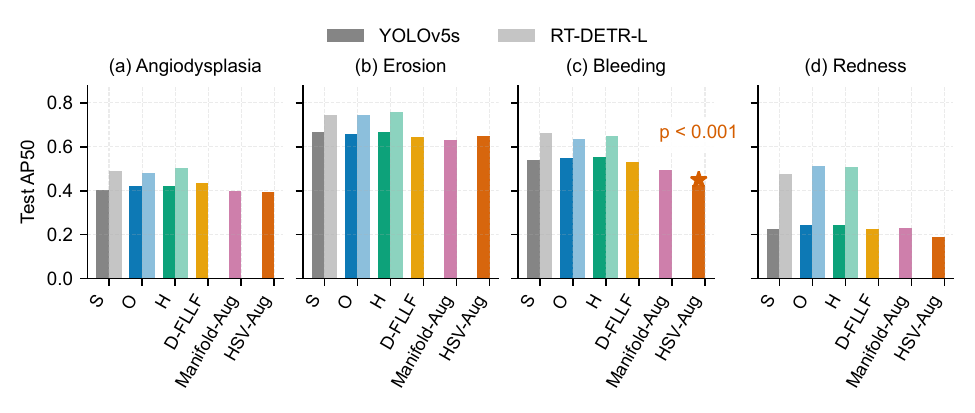}
\captionof{figure}{Four selected mucosal and vascular lesion categories: AP\textsubscript{50}, highlighting the \textsf{HSV-Aug} bleeding degradation.}
\label{fig:ibd}
\end{minipage}

\section{Discussion}
Our findings reframe color engineering for WCE lesion detection: under matched training and testing, color/contrast rendering is not an in-domain accuracy lever; within the tested photometric rendering shifts, the dominant operational risk is cross-rendering domain shift. For deployment, input-side 1D Lab quantile alignment preserves in-domain AP50 within the predefined tolerance and provides a cheap, retraining-free remedy for invertible photometric shifts, while dynamic per-epoch calibration-manifold sampling recovers most of the static variant's in-domain penalty and delivers the best absolute cross-rendering AP among augmentation controls (0.453, retention 0.97). Finally, because strong local detail enhancement violates strict lesion $\Delta E_{00}$ bounds without improving neural object detection, human psychophysical studies remain indispensable for defining clinically acceptable enhancement. Importantly, these findings do not contradict prior reports of detection gains after color or contrast preprocessing: when an enhancement step is evaluated with a frozen detector trained on a different photometric distribution, apparent gains can reflect implicit domain alignment rather than intrinsic in-domain superiority. Likewise, nonlinear restoration methods targeting severely underexposed, noisy, or signal-clipped frames lie outside the invertible photometric rendering family tested here and may exhibit different trade-offs.

Mechanistically, lightness shifts change the global mean and contrast seen by every convolutional channel and perturb batch-normalization statistics more than chroma rotations that preserve luminance structure. EndoViT keeps patch-level lesion-vs-normal information nearly unchanged (spread 0.005), whereas DINOv2 is less stable (0.075); detectors still collapse by 57--67\%, consistent with detector-level representation and decision-layer mismatches rather than a complete loss of patch-level lesion discriminability. A global monotonic Lab map can undo invertible tone/chroma shifts but not the local, rank-changing redistribution produced by CLAHE.

For deployment, decouple rendering from inference when the pipeline is known, or calibrate to the deployed rendering; otherwise 30 randomly sampled unlabeled target frames already recover nearly all of the full-test gain across \textsf{S}$\to$\textsf{O}, \textsf{S}$\to$\textsf{X}, and \textsf{H}$\to$\textsf{O}; because consecutive video frames are temporally correlated, validation on external sequences with examination IDs remains necessary before substituting a contiguous opening-frame buffer. Dynamic manifold sampling should be preferred over one frozen offline rendering.

\textbf{Limitations.}
Several limitations bound these conclusions. First, all experiments use the single-device SEE-AI dataset; its public release lacks examination identifiers, so imaging-cluster isolation does not guarantee patient-level independence, and external validation on other devices and on Kvasir-Capsule remains future work. Second, training budgets differed across architectures (640 px/50 epochs vs.\ 576 px/100 epochs), so cross-architecture comparisons represent feasibility under the current configurations rather than strictly equal-budget architectural rankings. Third, dynamic manifold augmentation was trained and validated only with YOLOv5s. Fourth, no physician observer study or ambient-adaptive display evaluation was included. Fifth, because the public SEE-AI release does not include patient sex metadata, SAGER sex-stratified analyses could not be performed.

\section{Conclusion}
Within the tested family of global color-calibration and constrained local-contrast renderings, matched-domain photometric rendering is not an accuracy lever for WCE lesion detection; the dominant operational risk is cross-rendering mismatch. Input-side Lab quantile alignment preserves in-domain AP50 within the predefined tolerance and is a retraining-free remedy for invertible photometric shifts, while per-epoch dynamic manifold sampling recovers most of the in-domain cost of static manifold augmentation and gives the best absolute cross-rendering AP among the augmentation controls. Strong local detail enhancement meets an empirical fidelity--detail envelope rather than a free gain, and equal-sensitivity reporting is necessary because fixed confidence thresholds invert cross-architecture false-positive rankings. These findings support decoupling display rendering from frozen detection inference and standardizing evaluation around cluster-isolated splits, multi-seed means, and equal-sensitivity operating points.

\section*{CRediT authorship contribution statement}
\textbf{Yihao Wen:} Conceptualization, Methodology, Software, Validation, Formal analysis, Investigation, Data curation, Writing -- original draft, Visualization, Project administration. \textbf{Jun Zeng:} Writing -- review and editing, Validation, Resources.

\section*{Declaration of competing interest}
The authors declare that they have no known competing financial interests or personal relationships that could have appeared to influence the work reported in this paper.

\section*{Funding}
This research did not receive any specific grant from funding agencies in the public, commercial, or not-for-profit sectors.

\section*{Declaration of generative AI and AI-assisted technologies in the manuscript preparation process}
During the preparation of this work the authors used generative AI tools to improve language clarity and LaTeX formatting. After using these tools, the authors reviewed and edited the content as needed and take full responsibility for the content of the published article.

\section*{Data availability}
The SEE-AI dataset \cite{seeai_dataset} is publicly available at \url{https://www.kaggle.com/datasets/capsuleyolo/kyucapsule}. The imaging-cluster split, derived benchmark metadata, and per-run evaluation results are available at \url{https://github.com/wenyihao239-alt/wce-color-contrast}.

\section*{Acknowledgments}
The authors thank the SEE-AI dataset contributors for making the capsule endoscopy images publicly available.

\begingroup\linespread{0.86}\selectfont

\endgroup

\end{document}